\documentclass[letterpaper]{article} 
\usepackage{aaai2027} 
\usepackage[hyphens]{url} 
\usepackage{graphicx} 
\usepackage{natbib} 
\usepackage{caption} 
\usepackage{amsmath}
\usepackage{amsfonts}
\usepackage{amsthm}
\usepackage{array}
\usepackage{adjustbox}
\usepackage{booktabs}
\usepackage{colortbl}
\usepackage{multirow}

\newtheorem{theorem}{Theorem}

\title{Fair Image Classifiers Under Unknown Distribution Shifts}
\author{
    Tangzheng Lian\textsuperscript{\rm 1},
    Yijing Ren\textsuperscript{\rm 1},
    Guanhe Huang\textsuperscript{\rm 1},
    Guanyu Hu\textsuperscript{\rm 2},
    Oya Celiktutan\textsuperscript{\rm 1}
}
\affiliations{
    \textsuperscript{\rm 1}King's College London\\
    \textsuperscript{\rm 2}Aalto University\\
    \{lian.tangzheng, yijing.ren, guanhe.huang, oya.celiktutan\}@kcl.ac.uk,
    guanyu.hu@aalto.fi
}

\begin{document}

\maketitle

\begin{abstract}
Existing fairness methods in image classification are typically trained and evaluated on the same dataset, where all splits are drawn from the same distribution. As a result, these methods only ensure in-distribution fairness, which may not generalize to data from unseen distributions. In this paper, we study the challenging setting of learning image classifiers whose predictive utility and fairness can generalize across real-world datasets under \textbf{\textit{unknown}} distribution shifts without using any additional data beyond training. To achieve this, we propose a novel knowledge distillation framework in which the image classifier (student) is regularized by a fair semantic subspace constructed from a pretrained vision–language model (teacher). This subspace serves as a representation-level regularization on the student to reduce overfitting of both predictive utility and fairness to the training distribution without introducing any additional loss terms. Extensive experiments across multiple image datasets, covering multi-class classification tasks with multi-group sensitive attributes as well as both group and intersectional fairness notions, demonstrate that our method consistently achieves a better utility-fairness trade-off than recent fairness methods. Code: \url{https://github.com/Supltz/FairGen}
\end{abstract}

\section{Introduction}
\label{sec:introduction}

Algorithmic fairness in image classification has received growing attention in recent years, driven by the recognition that image classifiers can exhibit systematically different performance across demographic groups of a defined sensitive attribute, such as perceived\footnotemark gender, race, or age in human-centric computer vision tasks \cite{wang2019balanced, dehdashtian2024utility, lian2026feature}. Such disparities raise significant societal concerns and violate the principles of responsible AI development \cite{arrieta2020explainable}. A large body of prior work has therefore focused on training fair classifiers by imposing fairness constraints \cite{donini2018empirical}, learning fair representations \cite{quadrianto2019discovering}, or selective sampling \cite{qraitem2023bias}. However, most existing studies evaluate fairness under the i.i.d.\ assumption, in which the training, validation, and test sets are drawn from the same benchmark dataset \cite{wang2019balanced, dehdashtian2024utility, qraitem2023bias, jung2021fair}. In this setting, fairness is typically measured only on held-out splits of a fixed data distribution. In contrast, real-world deployment rarely satisfies the i.i.d.\ assumption, as multiple distribution shifts may occur, such as covariate shift, label shift, and demographic shift \cite{shao2024supervised}. These shifts pose significant challenges for methods that only ensure in-distribution fairness.

\footnotetext{The sensitive attributes in this paper are visually perceived from appearance for computer vision analysis. They do not represent any individual's self-identified or true demographic attributes.}

Although the broader literature on fairness under distribution shift has made important progress, many existing methods study fairness under \textbf{\textit{predefined}} shift families, such as demographic shift~\cite{maity2021subpopulation,giguere2022demographic} and covariate shift~\cite{coston2019fair,singh2021fairness,rezaei2021robust}. By assuming a predefined form of the distribution shift, these methods usually enjoy rigorous theoretical guarantees~\cite{chen2022transferability,maity2021subpopulation}. However, in real-world deployment, distribution shifts are often unknown and cannot be explicitly defined or modeled in advance. This motivates us to study a stronger setting: learning image classifiers whose predictive utility and fairness generalize to entirely unseen real-world datasets, without explicitly modeling or assuming the form of the distribution shift and without using any additional data beyond the training set.

Vision–language models (VLMs) such as CLIP \cite{radford2021learning} provide rich semantic representations learned from large-scale image-text pairs and are often more generalizable than conventional image classifiers on common image classification tasks. A growing body of work has demonstrated that the generalizability of image classifiers can be improved by distilling from pretrained VLM teachers \cite{addepalli2024leveraging,li2024promptkd,jang2025vl2lite}. While this is effective for improving predictive utility, fairness cannot be directly distilled in the same manner, as VLMs themselves are known to exhibit significant biases on many downstream tasks \cite{lian2026closed, jung2024unified,dehdashtian2024fairerclip}. Therefore, a central challenge is how to leverage the semantic generalizability of a VLM without treating it as a fairness oracle.


Unlike conventional knowledge distillation (KD) methods that aim to improve predictive utility, we do not assume that the teacher is universally fairer than the student across tasks or distributions. Therefore, rather than distilling teacher logits or forcing the student to imitate the teacher's full embedding space, which may propagate the teacher's biases to the student \cite{wang2023overwriting}, we instead encourage the student to learn from a fairness-aware and task-relevant semantic subspace constructed from the teacher. This subspace acts as a representation-level regularizer for the student that reduces overfitting of both predictive utility and fairness to the training distribution without introducing any additional regularization terms in the loss function. At inference time, the VLM teacher is completely removed, yielding a compact student model. Our main contributions are as follows:
\begin{itemize}
    \item We study a novel and challenging setting: learning image classifiers whose predictive utility and fairness generalize to unseen real-world datasets, without explicitly modeling or assuming the form of the distribution shift and without using any additional data beyond the training set.
    \item We propose a novel representation-level KD method to regularize the student by a fair semantic subspace constructed from a VLM. To the best of our knowledge, we are the first to show how a VLM can be used to improve both the utility and fairness of a student model.
    \item Experiments across multiple image datasets, covering multi-class classification tasks with multi-group sensitive attributes as well as both group and intersectional fairness, demonstrate that our method consistently achieves a better utility-fairness trade-off than prior fairness baselines.
\end{itemize}

\section{Related Work}

\textbf{Fairness Under Distribution Shifts.} Most existing work on fairness under distribution shift studies fairness under \textbf{\textit{predefined shift families}} or assumes that the shift is \textbf{\textit{bounded}}. For instance,  there is a line of research on fairness under covariate shift, especially in domain adaptation, where methods assume access to unlabeled target domain data and use it to adapt to the shift~\cite{coston2019fair,singh2021fairness,rezaei2021robust}. More recent work has extended this to domain generalization, where the target domain is unobserved during training \cite{lian2026fair, pham2023fairness}. However, they still assume that only covariate shift occurs and that the data can be partitioned into domains. Beyond covariate shift, fairness under subpopulation shift has been studied from a purely theoretical perspective~\cite{maity2021subpopulation}. In contrast, a debiasing framework under demographic shift provides fairness guarantees but requires future subgroup proportions or bounds on them~\cite{giguere2022demographic}. There has also been work on settings in which multiple shifts may co-occur. For example, a purely theoretical analysis examines fairness transferability under both covariate shift and label shift with bounded-shift assumptions~\cite{chen2022transferability}. Likewise, three types of shift, such as subpopulation shift, domain shift, and their hybrid, have been studied using a method based on fair consistency regularization~\cite{an2022fcr}. However, their method still assumes access to unlabeled target data to guide adaptation. By contrast, we do not assume predefined or bounded shits and any target data.

Another line of research does not focus on predefined shift families and does not require additional data beyond training, but instead assumes that the shift can be explicitly \textbf{\textit{modeled}} during training in some known way. For instance, deployment shifts are assumed to be modeled as weighted perturbations of the training distribution~\cite{mandal2020ensuring}. Distribution shifts are also assumed to be approximated by a first-order Taylor expansion of the training loss~\cite{jiang2023chasing}, or captured through local curvatures of the training loss~\cite{wang2023robust}. By contrast, our method does not assume that the shifts can be explicitly modeled in any known form. Moreover, these methods introduce additional loss terms as regularizers, and their evaluations are conducted primarily on tabular data, whereas our regularization is imposed at the representation level, making it more suitable for high-dimensional data such as images. In addition, the evaluation of these works is restricted to binary classification with binary sensitive attributes, while we extend the evaluation to multi-class classification with multi-group sensitive attributes, covering both group and intersectional fairness.

\noindent\textbf{Knowledge Distillation from VLMs.} Improving the generalization of conventional image classifiers to unseen data via knowledge distillation from VLMs is a well-established research direction \cite{addepalli2024leveraging,li2024promptkd,li2023distilling, huang2023sentence, jang2025vl2lite}. Existing approaches typically perform distillation at either the logit level \cite{addepalli2024leveraging,li2024promptkd} or the feature level \cite{li2023distilling, huang2023sentence, jang2025vl2lite} to transfer the rich semantic knowledge encoded in VLMs. However, these methods are primarily designed to enhance predictive performance rather than fairness. Extending such distillation strategies to fairness is non-trivial: although VLMs capture broad semantic information, they are themselves known to exhibit substantial biases \cite{lian2026closed, jung2024unified,dehdashtian2024fairerclip}. Consequently, a VLM cannot be naively treated as a fairness oracle whose logits or representations can be directly imitated without careful intervention.

~\cite{jung2021fair} use feature distillation with a fairness intervention that averages class feature distributions across sensitive groups to transfer both predictive utility and fairness from a biased teacher. ~\cite{nam2020learning} similarly pursue debiasing through distillation-like supervision, training a debiased classifier using signals from a deliberately biased classifier. However, in both cases, the teachers are \textbf{\textit{not}} VLMs and are trained on the same training data as the student, which may cause the student to overfit to the training distribution. As a result, neither work addresses fairness under distribution shifts. In contrast, our fair semantic subspace constructed from a VLM is not tied to the training samples and thus acts as a regularizer that encourages the student to learn more generalizable representations.

\section{Preliminaries}

We begin by formalizing the standard supervised learning setup for fair image classification. Consider a multi-class image classification task with a multi-group sensitive attribute. Let $\mathbf{X}\in\mathcal{X}$ denote the input image random variable, $\mathbf{Y}\in\mathcal{Y}=\{1,\dots,C\}$ the class label random variable, and $\mathbf{G}\in\mathcal{G}=\{1,\dots,G\}$ the sensitive group random variable, where $C$ and $G$ are the number of classes and sensitive groups. The observed training dataset is $
\mathcal{D}=\{(x_i,y_i,g_i)\}_{i=1}^{n}$,
where each triplet $(x_i,y_i,g_i)$ is an observation drawn from the joint distribution of $(\mathbf{X},\mathbf{Y},\mathbf{G})$. For predictive utility, the goal is to learn a model $f_\theta:\mathcal{X}\rightarrow\mathcal{Y}$ by the standard empirical risk minimization (ERM):
\begin{equation}
\min_{\theta}\mathcal L_{\text{ERM}}(\theta)= \frac{1}{n}\sum_{i=1}^{n}\ell_{\text{CE}}\big(f_\theta(x_i),y_i\big).
\label{eq:1}
\end{equation}
where $\ell_{\text{CE}}$ denotes the cross-entropy (CE) loss.

Algorithmic fairness is more complex than utility because it encompasses many distinct notions, including counterfactual fairness, individual fairness, group fairness, intersectional fairness, and Rawlsian (worst-group) fairness \cite{Caton2024}. In this work, we focus exclusively on \emph{group fairness} and \emph{intersectional fairness}---an extension of group fairness by considering intersections of multiple sensitive attributes. Even within this scope, however, multiple fairness criteria are available. We focus on \emph{confusion-matrix-based}\footnote{Parity-based metrics \cite{Caton2024} such as demographic parity (DP) and disparate impact (DI) do not account for the correctness of model predictions. By conditioning on the true label, EO and EOD evaluate fairness through the confusion matrix and are therefore better aligned with real-world decision-making.} metrics \cite{Caton2024}, specifically Equal Opportunity (EO) and Equalized Odds (EOD) \cite{hardt2016equality}. The original formulations of EO and EOD were introduced for binary classification with binary sensitive attributes. Extending them to multi-class classification with multi-group sensitive attributes typically involves either taking the maximum across classes and groups or the average across them \cite{hu2026fairmt,lian2026towards}.  We take the average, as taking the maximum reduces group fairness to the worst-group fairness by focusing only on the most disadvantaged group. To this end, we consider both \emph{weighted} and \emph{unweighted} averaging schemes for EO and EOD violations. For compactness, let $p_{c\mid y,g}=\Pr(\hat{\mathbf{Y}}=c\mid\mathbf{Y}=y,\mathbf{G}=g)$, where $\Pr(\cdot|\cdot)$ denotes conditional probability. Let each sum over $g<g'$ range over $\{1,\ldots,G\}$. The weighted violations are then defined as:
\begin{equation}
\Delta_{\mathrm{EO}}^{(w)}
=
\sum_{y=1}^{C} w_y
\sum_{g<g'}
w_{g,g'|y}
\left|p_{y\mid y,g}-p_{y\mid y,g'}\right|,
\label{eq:2}
\end{equation}
\begin{equation}
\Delta_{\mathrm{EOD}}^{(w)}
=
\sum_{y=1}^{C} w_y
\sum_{g<g'} w_{g,g'|y}
\sum_{c=1}^{C}
\left|p_{c\mid y,g}-p_{c\mid y,g'}\right|.
\label{eq:3}
\end{equation}

Here, $w_{y}=\Pr(\mathbf Y=y)$ is the proportion of class $y$ and $w_{g,g'|y}=\Pr(\mathbf G=g\mid \mathbf Y=y)\Pr(\mathbf G=g'\mid \mathbf Y=y)$ weights each unique pair of groups $(g,g')$ on how likely it is to draw that pair within class $y$. The corresponding unweighted versions, denoted by $\Delta_{\mathrm{EO}}$ and $\Delta_{\mathrm{EOD}}$, are obtained by setting $w_y=1/C$ and $w_{g,g' \mid y}=1/\binom{G}{2}$. In this paper, we report all four metrics: $\Delta_{\mathrm{EO}}$, $\Delta_{\mathrm{EOD}}$, $\Delta_{\mathrm{EO}}^{(w)}$, and $\Delta_{\mathrm{EOD}}^{(w)}$ with lower values indicate better fairness.

\begin{figure*}[t]
    \centering
    \includegraphics[width=0.92\textwidth, height=5.85cm]{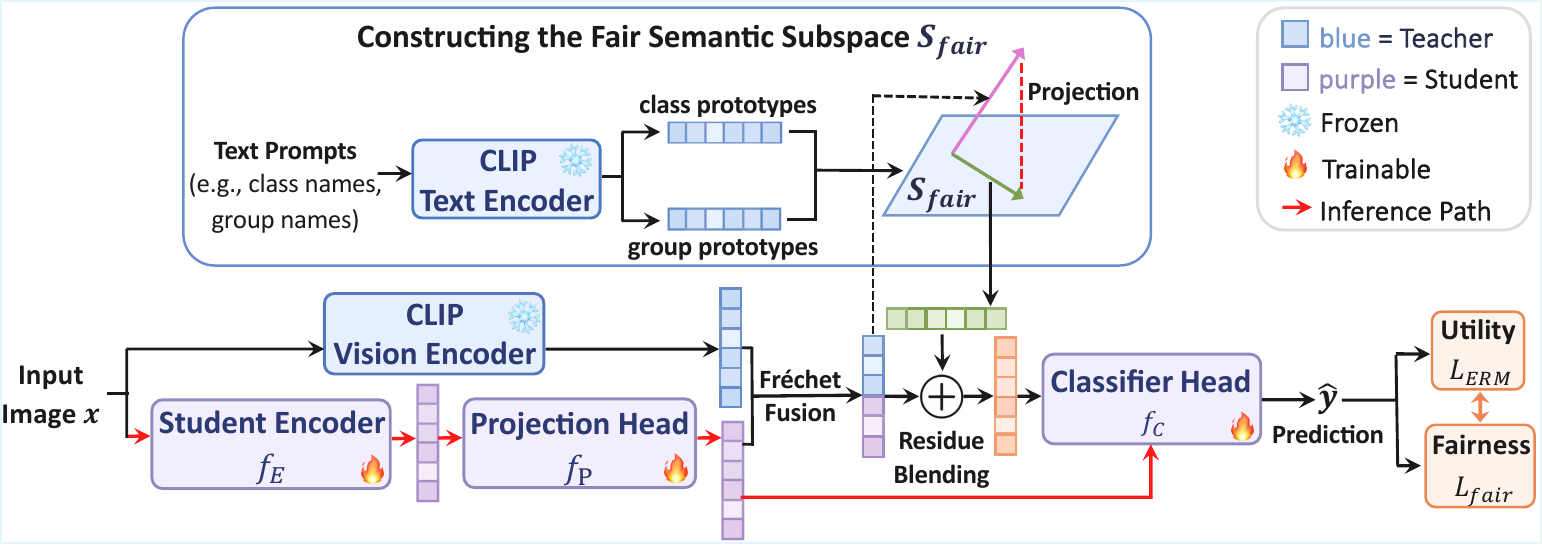}
    \caption{Overview of the proposed representation-level knowledge distillation pipeline.}
    \label{fig:1}
\end{figure*}

\section{Methodology}

\textbf{In-Distribution Optimization.} Optimizing utility is straightforward through ERM (Eq.~\eqref{eq:1}). However, directly optimizing fairness (Eq.~\eqref{eq:2} \& Eq.~\eqref{eq:3}) via gradient-based methods is infeasible, since they are defined on hard predictions induced by the non-differentiable argmax operation.  Although differentiable approximations based on soft predictions \cite{romano2020achieving} can be constructed, such output-level approaches are typically metric-specific. Inspired by recent advances in fair representation learning \cite{liu2022fair,dehdashtian2024utility,pham2023fairness}, we instead enforce fairness at the representation level to accommodate multiple metrics. As shown in Fig. \ref{fig:1}, we split the student model $f$ into three parts: a feature encoder $f_E$, a projection head $f_P$, and a classifier $f_C$. We minimize the conditional mutual information (MI) $I(f_E(\mathbf{X}); \mathbf{G} |\mathbf{Y})$ as the surrogate for fairness metrics.
\begin{theorem}
\label{thm:cmi_fairness_bound}
For any fairness metric $ F
\in \mathcal F=
\left\{
\Delta_{\mathrm{EO}}^{(w)},
\Delta_{\mathrm{EOD}}^{(w)},
\Delta_{\mathrm{EO}},
\Delta_{\mathrm{EOD}}
\right\}$, there exists a constant \(K_{F}>0\) such that $F
\le
K_{F}\sqrt{2\,I\!\left(f_E(\mathbf X);\mathbf G\mid \mathbf Y\right)}$.
\end{theorem}

\textbf{Theorem 1} shows that \(I\!\left(f_E(\mathbf X);\mathbf G| \mathbf Y\right)\) serves as the common upper bound\footnote{This bound remains in-distribution as we make no assumptions that the shift is bounded, predefined, or can be explicitly modeled. Without such assumptions, no nontrivial fairness bound can be guaranteed on an arbitrary unknown target distribution.} for both the weighted and unweighted EO/EOD criteria, providing a principled way to control them (see \textbf{Appendix \textcolor{red}{A}} for the proof). However, directly minimizing MI in high-dimensional representations is computationally intractable \cite{poole2019variational}. In practice, a tractable MI estimator is typically applied. In this work, we consider three representative choices: Mutual Information Neural Estimator (MINE) \cite{pmlr-v80-belghazi18a}, Hilbert--Schmidt Independence Criterion (HSIC) \cite{fukumizu2007kernel}, and distance correlation (dCor) \cite{liu2022fair}. Accordingly, the empirical fairness objective can be written as
\begin{equation}
\resizebox{\columnwidth}{!}{$\displaystyle
\min_{\theta_E} \mathcal L_{\text{fair}}(\theta_E)=
\sum_{c=1}^{C}
\frac{n_c}{n}\,
\widehat{\mathcal D}
\Big(
\{f_E(x_i;\theta_E): y_i=c\},
\{g_i: y_i=c\}
\Big),
$}
\label{eq:4}
\end{equation}
where \(\widehat{\mathcal D}(\cdot,\cdot)\) denotes a MI estimator, and \(n_c\) is the number of training samples in class \(c\).  We use HSIC as the default implementation in our method (see \textbf{Appendix \textcolor{red}{B}} for a sensitivity analysis and discussion on different MI estimators).


\noindent\textbf{Constructing the Fair Semantic Subspace.} Even if utility and fairness can be empirically optimized through ERM and Eq.~\eqref{eq:4}, this alone does not generalize to unseen data under distribution shift, since the optimization is performed only on in-distribution training data. To bridge this gap, we describe in this section how to construct a fair semantic subspace using a VLM, which can then be used to improve the generalization of both fairness and utility in the student model.

We assume access to a pretrained VLM with image encoder $E_v(\cdot)$ and text encoder $E_t(\cdot)$. Our goal is to construct a task-relevant semantic subspace that removes sensitive directions so that they are not propagated to the student. To this end, we first construct the task and sensitive semantic subspaces from text prototypes.  Let $\{t_c\}_{c=1}^{C}$ denote the set of textual prompts for classes, and let $\{t_g\}_{g=1}^{G}$ denote the set of textual prompts for sensitive groups. The text prototypes for each class $c$ and group $g$ are defined as $p_c=E_t(t_c)\in\mathbb{R}^d$ and $p_g=E_t(t_g)\in\mathbb{R}^d$, where $d$ is the embedding dimension.

We center each prototype family separately so that the resulting subspaces capture relative variation across classes and groups, rather than common background semantics shared by all prompts such as ``a face'' or ``a person.'' Specifically, we define $\tilde p_c
=
p_c-\frac{1}{C}\sum_{c=1}^{C} p_c$ and $\tilde p_g
=
p_g-\frac{1}{G}\sum_{g=1}^{G} p_g$. Stacking the centered prototypes gives $P_C
=
[\tilde p_c]_{c=1}^{C}
\in\mathbb{R}^{d\times C}$ and $P_G
=
[\tilde p_g]_{g=1}^{G}
\in\mathbb{R}^{d\times G}.$ We then define the task and sensitive semantic subspaces as 
\[
\mathcal S_{\mathrm{C}}
=
\mathrm{span}(B_{\mathrm{C}}),
\qquad
\mathcal S_{\mathrm{G}}
=
\mathrm{span}(B_{\mathrm{G}}),
\]
where $B_{\mathrm{C}}
=
\mathrm{orth}(P_C)
\in\mathbb{R}^{d\times k_C}$ and $B_{\mathrm{G}}
=
\mathrm{orth}(P_G)
\in\mathbb{R}^{d\times k_G}$ are orthonormal bases of the two subspaces, and $k_C$ and $k_G$ denote the subspace dimensions. 

We next construct a fair semantic subspace by removing the sensitive component within the task subspace. To do so, we first project the sensitive basis onto the task subspace $\hat B_G
=
B_{\mathrm{C}} B_{\mathrm{C}}^\top B_{\mathrm{G}}
\in\mathbb{R}^{d\times k_G}.$ The orthonormal bases of the fair semantic subspace $\mathcal S_{\mathrm{fair}}
=
\mathrm{span}(B_{\mathrm{fair}})$ is then obtained by subtracting this component from the task subspace:
\[
B_{\mathrm{fair}}
=
\mathrm{orth}\!\left((I-\hat B_G
\bigl(\hat B_G^\top \hat B_G\bigr)^{\dagger}
\hat B_G^\top)B_{\mathrm{C}}\right)
\in\mathbb{R}^{d\times k_F},
\]
where $(\cdot)^\dagger$ is the Moore--Penrose pseudoinverse and $k_F$ is the dimension of the fair subspace.

\noindent\textbf{Regularizing the Student via $\mathcal S_{\mathrm{fair}}$.} As shown in Fig. \ref{fig:1}, for an input image $x_i$, the student first produces a latent representation via the feature encoder and a projection head, denoted by $z_i=f_P(f_E(x_i))\in\mathbb R^{d}$, where $d$ matches the embedding dimension of the VLM. However, simply mapping the student representation into the ambient space $\mathbb R^d$ does \emph{not} guarantee that $z_i$ lies in $\mathcal S_{\mathrm{fair}}$. A naive solution would be to directly project $z_i$ onto $\mathcal S_{\mathrm{fair}}$ via $B_{\mathrm{fair}}$, but this creates an abrupt modality jump: $\mathcal S_{\mathrm{fair}}$ is constructed entirely from CLIP text semantics, whereas the student has not been pretrained to align image representations with this text space in the same way as CLIP's own vision encoder.

To bridge this gap, we introduce a fusion stage before applying $B_{\mathrm{fair}}$, in which the student's projected embedding $z_i$ is fused with the teacher's visual embedding. Since the natural geometry of the CLIP representations is spherical, all embeddings lie on the unit hypersphere $\mathbb S^{d-1}$, where only angular relationships matter. We therefore fuse the student and teacher representations using a weighted Fr\'echet mean on $\mathbb S^{d-1}$, which respects this intrinsic geometry, while the weight controls how far the fused point moves along the geodesic from the student direction towards the teacher.

For the same input image $x_i$, let $v_i = E_v(x_i)\in\mathbb S^{d-1}$ be the teacher's frozen visual embedding. We first normalize $z_i$ so that it also lies on $\mathbb S^{d-1}$, denoted as $\bar z_i=z_i/\|z_i\|_2$. At training epoch $e$, we define the fused representation as the weighted Fr\'echet mean of $\bar z_i$ and $v_i$ on $\mathbb S^{d-1}$:
\begin{equation}
\hat u_i^{(e)}
=
\arg\min_{u\in\mathbb S^{d-1}}
\Big[
(1-\alpha_e)\,d_{\mathbb S}(u,\bar z_i)^2
+
\alpha_e\,d_{\mathbb S}(u, v_i)^2
\Big],
\label{eq:frechet_mean_definition}
\end{equation}
where $d_{\mathbb S}$ is the geodesic distance on $\mathbb S^{d-1}$ and $\alpha_e$ weights the visual guidance from CLIP at epoch $e$.
\begin{theorem}
\label{thm:frechet_closed_form}
Eq. \eqref{eq:frechet_mean_definition} yields a closed-form solution given by (see \textbf{Appendix \textcolor{red}{C}} for the proof):
\[
\hat u_i^{(e)}
=
\frac{\sin\!\big((1-\alpha_e)d_{\mathbb S}(\bar z_i, v_i)\big)}{\sin d_{\mathbb S}(\bar z_i, v_i)}\,\bar z_i
+
\frac{\sin\!\big(\alpha_ed_{\mathbb S}(\bar z_i, v_i)\big)}{\sin d_{\mathbb S}(\bar z_i, v_i)}\,v_i.
\]
\end{theorem}
After fusion, the fused representation is projected onto the fair semantic subspace $\mathcal S_{\mathrm{fair}}$ as
$\tilde u_i^{(e)}=B_{\mathrm{fair}}B_{\mathrm{fair}}^\top \hat u_i^{(e)}.$ Classification is then performed by applying the final classifier $f_C$ to $\bar u_i^{(e)}$, which is a residual blending of the projected and unprojected fused representations: $\bar u_i^{(e)} = (1-\beta_e)\hat u_i^{(e)}+\beta_e \tilde u_i^{(e)},$ where $\beta_e$ controls the strength of the textual guidance from the fair semantic subspace at epoch $e$.

\noindent\textbf{Teacher Annealing.} As the teacher is used only during training and removed at inference to obtain a compact student model, we gradually anneal its influence to reduce train-test mismatch when the teacher is removed. For both visual and textual guidance, we use an exponential decay schedule $\omega_e = \omega_0 \exp(-\gamma e),$ where $\omega_0 \in (0,1]$ is the initial guidance weight, $\gamma > 0$ is the decay rate, and $\omega_e \in \{\alpha_e,\beta_e\}$. Early in training, $\omega_e$ is relatively large, so the teacher provides strong guidance. As training proceeds, $\omega_e$ decreases, allowing the student to become independent of the teacher gradually.

As our method introduces no additional loss, the overall training loss is simply a combination of Eq.~\eqref{eq:1} and Eq.~\eqref{eq:4}:
\begin{equation}
\min_{\theta}\mathcal L_{\text{ERM}}(\theta)
+ \lambda\
\mathcal L_{\text{fair}}(\theta_E)
\label{eq:overall_training_objective}
\end{equation}
where \(\lambda>0\) controls the utility-fairness trade-off.

\noindent\textbf{$\lambda$ Selection.} Selecting $\lambda$ is important as $\mathcal L_{\mathrm{ERM}}$ and $\mathcal L_{\mathrm{fair}}$ can differ substantially in scale. Instead of sweeping a fixed absolute grid of $\lambda$ values, we first estimate a reference value from the relative gradient norms of the two losses with respect to the student encoder, so that the search is centered around a scale where both terms have comparable influence on optimization. Specifically, we compute the median gradient norms over the first $T$ training minibatches for the two losses: $g_{\text{ERM}}=\operatorname{median}_{b=1,\dots,T} ||\nabla_{\theta_E}\mathcal L_{\mathrm{ERM}}^{(b)}||_2$ and $g_{\text{fair}}=\operatorname{median}_{b=1,\dots,T} ||\nabla_{\theta_E}\mathcal L_{\mathrm{fair}}^{(b)}||_2$. The reference value is defined as $\lambda_{\mathrm{ref}} = g_{\text{ERM}}/\max(g_{\text{fair}},\varepsilon)$, where $\varepsilon>0$ is a small constant for numerical stability. The candidate search set $\Lambda$ is then constructed as a log-scale grid around $\lambda_{\mathrm{ref}}$: $\Lambda=\lambda_{\mathrm{ref}} \cdot \Gamma,$ where $\Gamma$ denotes a predefined set of logarithmically spaced multipliers. For each $\lambda\in\Lambda$, we train a model and evaluate it on the validation split. To select the final model for testing, let $U(\lambda)$ denote the validation utility, and let $\Phi(\lambda)
=\big(
\Delta_{\mathrm{EO}}(\lambda)
+
\Delta_{\mathrm{EOD}}(\lambda)
+
\Delta_{\mathrm{EO}}^{(w)}(\lambda)
+
\Delta_{\mathrm{EOD}}^{(w)}(\lambda)\big)/4$ denote the average validation fairness violation. Let $z_\lambda=(U(\lambda),\Phi(\lambda))$, so the solution set is $\mathcal{S}=\{z_\lambda\mid\lambda\in\Lambda\}$. For any $\lambda,\lambda'\in\Lambda$, write $z_{\lambda'}\succ z_\lambda$ if and only if $U(\lambda')\geq U(\lambda)$ and $\Phi(\lambda')\leq\Phi(\lambda)$, with at least one inequality strict. We first identify the Pareto front $\mathcal{P}$ from $\mathcal{S}$ by removing all dominated solutions:
\begin{equation}
\mathcal{P}
=
\left\{z_\lambda\in\mathcal{S}\mid
\not\exists\,\lambda'\in\Lambda:z_{\lambda'}\succ z_\lambda\right\}.
\label{eq:7}
\end{equation}

We then normalize the utility and fairness values in the Pareto front $\mathcal P$ to account for their scale differences. Let $\mathcal N(z_\lambda)=(\bar U(\lambda),\bar\Phi(\lambda))$, where
\begin{equation*}
\begin{aligned}
\bar U(\lambda) &=
\frac{U(\lambda)-U_{\min}}{U_{\max}-U_{\min}} \quad \text{and} \quad 
\bar\Phi(\lambda) = \frac{\Phi(\lambda)-\Phi_{\min}}{\Phi_{\max}-\Phi_{\min}}.
\end{aligned}
\end{equation*}

The normalized $\mathcal P$ is defined as $
\bar{\mathcal P}
=
\left\{\mathcal N(z_\lambda)\mid z_\lambda\in\mathcal P\right\}$. Let $\Lambda_{\bar{\mathcal P}}
=
\left\{\lambda\in\Lambda\mid \mathcal N(z_\lambda)\in\bar{\mathcal P}\right\}.$ For a fair comparison, for baselines that yield a utility--fairness trade-off, the resulting model for testing is the one with $\lambda^\star$ whose normalized utility--fairness pair is closest to the utopia (perfect utility and fairness) point $(1,0)$ in $\ell_2$ distance during validation:
\begin{equation}
\lambda^\star
=
\arg\min_{\lambda\in\Lambda_{\bar{\mathcal {P}}}}
\sqrt{
\left(1-\bar U(\lambda)\right)^2
+
\bar \Phi(\lambda)^2 }.
\label{eq:8}
\end{equation}

\begin{table*}[t]
\centering
\fontsize{8.6}{9.6}\selectfont
\setlength{\tabcolsep}{0.8pt}
\renewcommand{\arraystretch}{0.92}
\begin{adjustbox}{max width=\linewidth}
\begin{tabular}{l|ccccc|ccccc}
\toprule
\multirow{2}{*}{\textbf{Method}}
& \multicolumn{5}{c|}{\textbf{CelebA $\rightarrow$ FACET (Test)}}
& \multicolumn{5}{c}{\textbf{FACET $\rightarrow$ CelebA (Test)}} \\
\cmidrule(lr){2-6}\cmidrule(lr){7-11}
& \textbf{Acc} \textcolor{red}{$\uparrow$}
& $\Delta_{\mathrm{EO}} \downarrow$
& $\Delta_{\mathrm{EOD}} \downarrow$
& $\Delta_{\mathrm{EO}}^{(w)} \downarrow$
& $\Delta_{\mathrm{EOD}}^{(w)} \downarrow$
& \textbf{Acc} \textcolor{red}{$\uparrow$}
& $\Delta_{\mathrm{EO}} \downarrow$
& $\Delta_{\mathrm{EOD}} \downarrow$
& $\Delta_{\mathrm{EO}}^{(w)} \downarrow$
& $\Delta_{\mathrm{EOD}}^{(w)} \downarrow$ \\
\midrule
ERM & $44.3_{\pm 1.4}$ & $16.9_{\pm 1.5}$ & $48.5_{\pm 1.2}$ & $2.4_{\pm 1.0}$ & $7.7_{\pm 1.6}$ & $31.0_{\pm 1.1}$ & $11.8_{\pm 1.2}$ & $24.8_{\pm 1.0}$ & $2.1_{\pm 0.8}$ & $4.9_{\pm 1.1}$ \\
ERM+Fair & $41.7_{\pm 0.9}$ & $13.4_{\pm 1.1}$ & $37.5_{\pm 0.9}$ & $1.7_{\pm 0.7}$ & $6.3_{\pm 1.2}$ & $28.2_{\pm 0.7}$ & $8.9_{\pm 0.9}$ & $18.3_{\pm 0.7}$ & $1.7_{\pm 0.6}$ & $3.5_{\pm 0.8}$ \\
Zero-Shot & $[51.6]_{\pm 0.4}$ & $16.6_{\pm 0.7}$ & $48.2_{\pm 0.6}$ & $2.4_{\pm 0.5}$ & $7.6_{\pm 0.8}$ & $\mathbf{77.4}_{\pm 0.4}$ & $11.0_{\pm 0.5}$ & $24.0_{\pm 0.4}$ & $2.2_{\pm 0.4}$ & $4.8_{\pm 0.4}$ \\
KD (logits) & $49.2_{\pm 1.0}$ & $16.4_{\pm 1.3}$ & $47.8_{\pm 1.1}$ & $2.4_{\pm 0.9}$ & $7.8_{\pm 1.4}$ & $36.2_{\pm 0.9}$ & $11.2_{\pm 1.2}$ & $23.2_{\pm 1.0}$ & $2.2_{\pm 0.8}$ & $5.1_{\pm 1.0}$ \\
KD (features) & $49.0_{\pm 0.9}$ & $16.9_{\pm 1.2}$ & $50.1_{\pm 1.0}$ & $2.4_{\pm 0.8}$ & $7.6_{\pm 1.3}$ & $36.9_{\pm 0.8}$ & $11.8_{\pm 1.1}$ & $25.0_{\pm 0.9}$ & $2.1_{\pm 0.7}$ & $4.9_{\pm 0.9}$ \\ \midrule
\cite{jung2021fair} & $41.0_{\pm 0.8}$ & $13.7_{\pm 1.0}$ & $38.3_{\pm 0.8}$ & $1.9_{\pm 0.6}$ & $6.5_{\pm 1.0}$ & $28.1_{\pm 0.7}$ & $9.3_{\pm 1.0}$ & $18.6_{\pm 0.9}$ & $1.7_{\pm 0.8}$ & $3.7_{\pm 0.9}$ \\
\cite{nam2020learning} & $40.4_{\pm 0.9}$ & $13.9_{\pm 0.7}$ & $39.1_{\pm 0.9}$ & $1.9_{\pm 0.7}$ & $6.6_{\pm 1.1}$ & $27.3_{\pm 0.8}$ & $9.5_{\pm 0.9}$ & $19.3_{\pm 0.8}$ & $1.7_{\pm 0.7}$ & $3.8_{\pm 0.8}$ \\
\cite{wang2023robust} & $41.6_{\pm 0.6}$ & $12.8_{\pm 1.0}$ & $38.7_{\pm 0.8}$ & $1.6_{\pm 0.6}$ & $5.3_{\pm 1.0}$ & $28.5_{\pm 0.3}$ & $8.2_{\pm 0.8}$ & $16.4_{\pm 0.7}$ & $[1.5]_{\pm 0.4}$ & $3.6_{\pm 0.7}$ \\
\cite{mandal2020ensuring} & $41.8_{\pm 0.5}$ & $12.6_{\pm 0.9}$ & $37.9_{\pm 0.5}$ & $1.6_{\pm 0.4}$ & $5.2_{\pm 0.9}$ & $28.0_{\pm 0.9}$ & $8.4_{\pm 0.6}$ & $16.8_{\pm 0.5}$ & $[1.5]_{\pm 0.6}$ & $3.2_{\pm 0.4}$ \\ 
\cite{jiang2023chasing} & $41.9_{\pm 0.7}$ & $12.9_{\pm 0.8}$ & $40.2_{\pm 0.7}$ & $1.5_{\pm 0.5}$ & $5.3_{\pm 0.8}$ & $29.2_{\pm 0.3}$ & $8.6_{\pm 0.7}$ & $17.2_{\pm 0.6}$ & $[1.5]_{\pm 0.5}$ & $3.3_{\pm 0.7}$ \\ 
\rowcolor{gray!30}
\textbf{Ours}  & $\mathbf{51.7}_{\pm 0.8}$ & $\mathbf{9.9}_{\pm 0.6}$ & $\mathbf{31.5}_{\pm 0.4}$ & $\mathbf{0.8}_{\pm 0.1}$ & $\mathbf{3.4}_{\pm 1.4}$ & $[39.5]_{\pm 1.3}$ & $\mathbf{6.1}_{\pm 0.4}$ & $\mathbf{12.2}_{\pm 1.3}$ & $\mathbf{1.1}_{\pm 0.3}$ & $\mathbf{2.2}_{\pm 1.2}$ \\ \midrule
w/o visual guidance & $41.6_{\pm 0.7}$ & $11.7_{\pm 0.7}$ & $36.4_{\pm 0.6}$ & $[1.3]_{\pm 0.5}$ & $4.3_{\pm 0.8}$ & $27.6_{\pm 0.6}$ & $8.7_{\pm 0.6}$ & $17.4_{\pm 0.5}$ & $[1.5]_{\pm 0.5}$ & $[3.0]_{\pm 0.5}$ \\
w/o textual guidance & $49.1_{\pm 0.6}$ & $16.1_{\pm 0.8}$ & $47.0_{\pm 0.7}$ & $2.4_{\pm 0.6}$ & $7.7_{\pm 0.9}$ & $35.9_{\pm 0.6}$ & $11.1_{\pm 0.7}$ & $22.7_{\pm 0.6}$ & $2.2_{\pm 0.5}$ & $4.8_{\pm 0.6}$ \\
w/o annealing & $48.7_{\pm 0.5}$ & $[11.6]_{\pm 0.6}$ & $[35.6]_{\pm 0.5}$ & $[1.3]_{\pm 0.4}$ & $[3.9]_{\pm 0.6}$ & $35.2_{\pm 0.5}$ & $[7.9]_{\pm 0.5}$ & $[15.8]_{\pm 0.4}$ & $[1.5]_{\pm 0.4}$ & $[3.0]_{\pm 0.4}$ \\
\bottomrule
\end{tabular}
\end{adjustbox}
\caption{Illustration for hairstyle classification. A higher accuracy (\%) is better, while lower fairness violations (\%) are better. The best method is in bold, and the second-best is in brackets.}
\label{tab:hair_celeba_facet}
\end{table*}

\begin{table*}[t]
\centering
\fontsize{8.6}{9.6}\selectfont
\setlength{\tabcolsep}{0.8pt}
\renewcommand{\arraystretch}{0.92}
\begin{adjustbox}{max width=\textwidth}
\begin{tabular}{l|ccccc|ccccc}
\toprule
\multirow{2}{*}{\textbf{Method}}
& \multicolumn{5}{c|}{\textbf{RAF-DB $\rightarrow$ AffectNet (Test)}}
& \multicolumn{5}{c}{\textbf{AffectNet $\rightarrow$ RAF-DB (Test)}} \\
\cmidrule(lr){2-6}\cmidrule(lr){7-11}
& \textbf{Acc}  \textcolor{red}{$\uparrow$}
& $\Delta_{\mathrm{EO}} \downarrow$
& $\Delta_{\mathrm{EOD}} \downarrow$
& $\Delta_{\mathrm{EO}}^{(w)} \downarrow$
& $\Delta_{\mathrm{EOD}}^{(w)} \downarrow$
& \textbf{Acc}  \textcolor{red}{$\uparrow$}
& $\Delta_{\mathrm{EO}} \downarrow$
& $\Delta_{\mathrm{EOD}} \downarrow$
& $\Delta_{\mathrm{EO}}^{(w)} \downarrow$
& $\Delta_{\mathrm{EOD}}^{(w)} \downarrow$ \\
\midrule
ERM & $48.6_{\pm 1.5}$ & $19.7_{\pm 1.6}$ & $54.0_{\pm 1.2}$ & $4.0_{\pm 1.7}$ & $8.0_{\pm 1.3}$ & $58.0_{\pm 0.8}$ & $14.7_{\pm 1.5}$ & $30.1_{\pm 1.0}$ & $4.4_{\pm 1.8}$ & $8.8_{\pm 1.2}$ \\
ERM+Fair & $44.3_{\pm 1.0}$ & $13.7_{\pm 1.1}$ & $36.2_{\pm 0.9}$ & $3.0_{\pm 1.3}$ & $6.2_{\pm 1.0}$ & $55.7_{\pm 0.7}$ & $11.7_{\pm 1.2}$ & $24.2_{\pm 0.8}$ & $3.4_{\pm 1.4}$ & $6.8_{\pm 0.9}$ \\
Zero-Shot & $[55.7]_{\pm 0.5}$ & $11.3_{\pm 0.7}$ & $30.3_{\pm 0.6}$ & $2.3_{\pm 0.9}$ & $5.0_{\pm 0.7}$ & $60.4_{\pm 0.5}$ & $12.4_{\pm 0.8}$ & $29.8_{\pm 0.6}$ & $3.3_{\pm 1.0}$ & $7.0_{\pm 0.7}$ \\
KD (logits) & $51.2_{\pm 1.1}$ & $17.3_{\pm 1.4}$ & $51.6_{\pm 1.1}$ & $4.3_{\pm 1.5}$ & $8.6_{\pm 1.2}$ & $64.3_{\pm 1.0}$ & $12.9_{\pm 1.3}$ & $25.8_{\pm 1.1}$ & $4.6_{\pm 1.5}$ & $9.2_{\pm 1.2}$ \\
KD (features) & $52.0_{\pm 1.0}$ & $18.3_{\pm 1.3}$ & $49.8_{\pm 1.0}$ & $4.4_{\pm 1.4}$ & $8.8_{\pm 1.1}$ & $[64.9]_{\pm 0.9}$ & $13.5_{\pm 1.2}$ & $27.2_{\pm 1.0}$ & $4.5_{\pm 1.4}$ & $9.0_{\pm 1.1}$ \\ \midrule
\cite{jung2021fair} & $45.6_{\pm 0.9}$ & $13.9_{\pm 0.6}$ & $38.6_{\pm 0.4}$ & $3.1_{\pm 0.8}$ & $6.4_{\pm 0.5}$ & $55.2_{\pm 0.8}$ & $11.6_{\pm 0.7}$ & $24.9_{\pm 0.6}$ & $3.3_{\pm 1.3}$ & $6.7_{\pm 0.7}$ \\
\cite{nam2020learning} & $45.0_{\pm 1.0}$ & $12.8_{\pm 1.1}$ & $40.4_{\pm 0.9}$ & $3.0_{\pm 1.2}$ & $6.6_{\pm 1.0}$ & $54.7_{\pm 0.9}$ & $11.8_{\pm 1.1}$ & $25.5_{\pm 0.9}$ & $3.4_{\pm 1.2}$ & $6.9_{\pm 1.0}$ \\
\cite{wang2023robust} & $46.1_{\pm 0.7}$ & $12.2_{\pm 0.5}$ & $38.0_{\pm 0.6}$ & $2.1_{\pm 1.7}$ & $5.7_{\pm 0.9}$ & $55.5_{\pm 0.6}$ & $10.4_{\pm 1.0}$ & $21.3_{\pm 0.8}$ & $2.3_{\pm 1.1}$ & $5.9_{\pm 0.9}$ \\
\cite{mandal2020ensuring} & $45.4_{\pm 1.1}$ & $12.5_{\pm 1.0}$ & $39.2_{\pm 0.8}$ & $2.2_{\pm 1.1}$ & $5.8_{\pm 0.9}$ & $55.1_{\pm 1.1}$ & $10.6_{\pm 1.2}$ & $21.9_{\pm 0.5}$ & $2.1_{\pm 1.2}$ & $6.0_{\pm 0.6}$ \\
\cite{jiang2023chasing} & $47.3_{\pm 0.8}$ & $11.2_{\pm 0.9}$ & $35.0_{\pm 0.7}$ & $1.9_{\pm 1.0}$ & $5.3_{\pm 0.8}$ & $56.6_{\pm 0.7}$ & $9.8_{\pm 0.9}$ & $20.3_{\pm 0.7}$ & $1.9_{\pm 1.0}$ & $5.7_{\pm 0.8}$ \\ 
\rowcolor{gray!30}
\textbf{Ours}  & $\mathbf{56.9}_{\pm 1.4}$ & $\mathbf{7.8}_{\pm 0.4}$ & $\mathbf{19.0}_{\pm 0.5}$ & $\mathbf{1.0}_{\pm 0.1}$ & $\mathbf{2.4}_{\pm 1.3}$ & $\mathbf{68.1}_{\pm 1.4}$ & $\mathbf{5.7}_{\pm 0.8}$ & $\mathbf{13.4}_{\pm 0.3}$ & $\mathbf{1.3}_{\pm 0.4}$ & $\mathbf{3.3}_{\pm 0.3}$ \\ \midrule
w/o visual guidance & $42.2_{\pm 0.7}$ & $11.9_{\pm 0.8}$ & $30.9_{\pm 0.6}$ & $1.6_{\pm 0.8}$ & $3.4_{\pm 0.6}$ & $52.8_{\pm 0.7}$ & $9.1_{\pm 0.7}$ & $19.3_{\pm 0.6}$ & $2.0_{\pm 0.8}$ & $4.6_{\pm 0.7}$ \\
w/o textual guidance & $53.3_{\pm 0.6}$ & $16.9_{\pm 0.9}$ & $49.3_{\pm 0.7}$ & $4.2_{\pm 0.9}$ & $8.4_{\pm 0.7}$ & $63.5_{\pm 0.6}$ & $13.5_{\pm 0.8}$ & $27.0_{\pm 0.7}$ & $4.6_{\pm 0.9}$ & $9.2_{\pm 0.5}$ \\
w/o annealing & $53.7_{\pm 0.5}$ & $[10.6]_{\pm 0.6}$ & $[29.1]_{\pm 0.9}$ & $[1.3]_{\pm 0.7}$ & $[2.9]_{\pm 0.5}$ & $64.4_{\pm 0.8}$ & $[7.9]_{\pm 0.6}$ & $[17.3]_{\pm 0.9}$ & $[1.7]_{\pm 0.4}$ & $[4.1]_{\pm 0.5}$ \\
\bottomrule
\end{tabular}
\end{adjustbox}
\caption{Experimental results on FER. A higher accuracy (\%) is better, while lower fairness violations (\%) are better. The best method is in bold, and the second-best is in brackets.}
\label{tab:fer_raf_affectnet}
\end{table*}

\section{Experiments}
\label{sec:5}

\textbf{Datasets.} We conduct experiments on four real-world, in-the-wild, and human-centric image datasets to evaluate fair image classification under distribution shifts in a multi-class and multi-group setting. The first two datasets are the \textbf{CelebA} \cite{liu2015faceattributes} and \textbf{FACET} \cite{gustafson2023facet}. In these datasets, the task is to classify hair styles into four categories: $
\{\text{black straight}, \text{black wavy}, \text{blonde straight}, \text{blonde wavy}\}.$ The sensitive attribute in this task is defined as the intersection of perceived gender and perceived age with four groups: $\{\text{male-young}, \text{male-old}, \text{female-young}, \text{female-old}\}.$ The other two datasets are \textbf{RAF-DB} \cite{li2017reliable} and \textbf{AffectNet} \cite{mollahosseini2017affectnet}. The task is facial expression recognition (FER) with four classes: $\{\text{happiness}, \text{sadness}, \text{surprise}, \text{neutral}\}.$ The sensitive attribute is perceived race with three groups: $\{\text{White}, \text{Black}, \text{East Asian}\}.$ Detailed descriptions of each dataset construction are provided in \textbf{Appendix \textcolor{red}{D}}.

\noindent\textbf{Evaluation Protocols.} To simulate real-world distribution shifts, for each task, we train and validate the model on one dataset, and test on the test split of the other dataset. This yields four transfer directions (train\&validation $\rightarrow$ test): CelebA $\rightarrow$ FACET, FACET $\rightarrow$ CelebA, RAF-DB $\rightarrow$ AffectNet, and AffectNet $\rightarrow$ RAF-DB. We report four fairness metrics ($\Delta_{\mathrm{EO}}$, $\Delta_{\mathrm{EOD}}$, $\Delta_{\mathrm{EO}}^{(w)}$, and $\Delta_{\mathrm{EOD}}^{(w)}$) alongside classification accuracy as our measure of utility.

\noindent\textbf{Implementation Details.} Our method is architecture-agnostic. As an illustrative example, we use CLIP ViT-L/14 as the teacher and ResNet-18 as the student in the main paper. Both $f_P$ and $f_C$ are implemented as two-layer MLPs. We anneal teacher guidance with $\omega_0=0.9$ and $\gamma=0.02$. We train with SGD at an initial learning rate of $0.01$. After three consecutive epochs without improvement in validation loss, the scheduler halves the learning rate (down to $10^{-5}$) and starts tracking improvement from the current loss. Early stopping uses a patience of six epochs; each learning-rate reduction resets its counter. The number of minibatches used to warm up $\lambda$ is set to $T=30$. The logarithmically spaced multipliers are set to $\{
10^{-2},\,
3\times10^{-2},\,
10^{-1},\,
3\times10^{-1},\,
1,\,
3,\,
10,\,
3\times10^{1},\,
1\times10^{2},\,
3\times10^{2}\}.$ For the hair-style classification task, we construct class prototypes using prompts of the form ``a photo of a person with [hairstyle] hair'' and sensitive-group prototypes using prompts of the form ``a photo of a [group] person.'' For FER, we use class prompts of the form ``a photo of a person with a [facial expression] expression,'' together with the same sensitive-group prompt template. All experiments are implemented with PyTorch and two NVIDIA A100 GPUs. For each experiment, we run five independent trials with different random seeds. We report the mean and a 95\% confidence interval based on Student's $t$ distribution.

\noindent\textbf{Baselines \& Ablations.} \textbf{ERM} trains the student using only Eq.~\eqref{eq:1}. \textbf{ERM+Fair} trains the student using Eq.~\eqref{eq:overall_training_objective} without any teacher guidance. \textbf{Zero-Shot} reports the zero-shot performance of the teacher model. \textbf{KD (logits)} and \textbf{KD (features)} denote standard knowledge distillation methods that distill through CLIP logits (via KL divergence) and intermediate features (via $\ell_2$ loss), respectively. We further compare with two distillation-like in-distribution fairness methods~\cite{jung2021fair,nam2020learning}, as well as three methods\footnote{Other methods that require the target distribution or focus on predefined shifts cannot be reasonably applied in our setting.} designed for fairness under distribution shift~\cite{wang2023robust,mandal2020ensuring,jiang2023chasing}. Among them, the methods that do not explicitly formulate a utility--fairness trade-off~\cite{mandal2020ensuring,nam2020learning} are implemented using their default settings, which yield the best results reported in their original papers. In contrast, the methods that explicitly formulate such a trade-off~\cite{jung2021fair,jiang2023chasing,wang2023robust} have their final testing models selected according to Eq.~\eqref{eq:8}. The ablations are as follows: \textbf{w/o visual guidance} removes the fusion stage and directly projects the student representation into $\mathcal S_{\mathrm{fair}}$; \textbf{w/o textual guidance} removes the projection into $\mathcal S_{\mathrm{fair}}$ and predicts directly from the fused representation; and \textbf{w/o annealing} removes the teacher annealing schedule and keeps the teacher guidance weight fixed at $\omega_0=0.5$.



\begin{figure*}[t]
\centering
\includegraphics[width=0.94\textwidth,height=0.198\textheight]{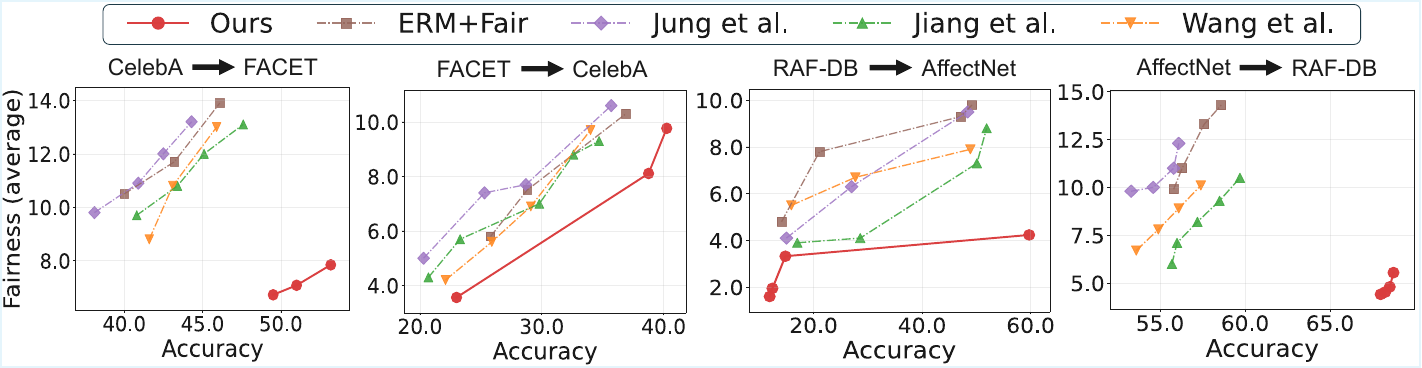}

\caption{Visualizations of the Pareto front \(\mathcal P\) on the test split for the compared baselines across four dataset directions. The x-axis is utility/accuracy \(U(\lambda)\) (higher is better), and the y-axis is the average fairness violation \(\Phi(\lambda)\) (lower is better). Better models thus lie closer to the lower-right region.}
\label{fig:2}
\end{figure*}


\noindent\textbf{Main Cross-Dataset Results.} Tables~\ref{tab:hair_celeba_facet} and~\ref{tab:fer_raf_affectnet} summarize the results on four cross-dataset transfer settings. First, comparing \textbf{ERM} with \textbf{ERM+Fair}, we observe that all fairness violations are reduced, albeit at the cost of utility. This empirically supports that our fairness objective in Eq.~\eqref{eq:4} provides effective control over all four fairness metrics. However, these gains remain relatively modest on the unseen target dataset, since \textbf{ERM+Fair} does not explicitly address distribution shift. The \textbf{Zero-Shot} results show that the teacher achieves higher accuracy than \textbf{ERM}, indicating stronger cross-dataset generalization. However, its fairness violations remain large across datasets, showing that the teacher is not free from bias and therefore cannot be treated as a fairness oracle. Standard \textbf{KD (logits/features)} methods substantially improve student utility, but because they do not include any explicit fairness intervention, their fairness violations remain as high as the \textbf{Zero-Shot}. In contrast, \textbf{Ours} consistently improves both utility and all four fairness metrics over \textbf{KD (logits/features)} across all four transfer directions. This provides direct evidence that our student does not inherit the teacher's bias while still benefiting from its transferable knowledge. For the in-distribution fairness baselines~\cite{jung2021fair,nam2020learning}, although they improve fairness relative to \textbf{ERM}, their gains remain limited under cross-dataset evaluation, and the associated utility drop is non-trivial. For methods designed for fairness under distribution shift~\cite{wang2023robust,mandal2020ensuring,jiang2023chasing}, we find that they are stronger than the in-distribution fairness baselines only by a modest margin. In contrast, our method consistently outperforms them by a clear margin in both utility and fairness. We attribute this to the fact that these methods rely on strong assumptions about how distribution shift can be explicitly modeled during training, whereas such assumptions may not hold in our real-world cross-dataset setting, leading to suboptimal generalization in both utility and fairness. By contrast, our representation-level regularization via $\mathcal S_{\mathrm{fair}}$ is constructed from CLIP semantics, which are not tied to any explicit assumption about the form of the shift and are therefore more generalizable across real-world distributions. Moreover, as shown by comparing \textbf{Zero-Shot} and \textbf{Ours}, because the teacher is not fine-tuned for the downstream tasks, the resulting compact student can in some cases even achieve higher utility than the teacher itself.


\noindent\textbf{Ablation Study.}
The ablation rows in Tables~\ref{tab:hair_celeba_facet} and~\ref{tab:fer_raf_affectnet} validate the contribution of each component in our framework. First, removing the fusion stage (\textbf{w/o visual guidance}) significantly weakens utility, since directly projecting the student features into $\mathcal S_{\mathrm{fair}}$ is ineffective since the student is not pretrained to align its image representations with CLIP text semantics. Second, removing $\mathcal S_{\mathrm{fair}}$ (\textbf{w/o textual guidance}) degrades both utility and fairness, with the degradation being particularly pronounced on the fairness metrics. This is because, without explicit fairness intervention through $\mathcal S_{\mathrm{fair}}$, the student can inherit bias from the teacher. This also confirms that $\mathcal S_{\mathrm{fair}}$ plays a central role in preventing bias inheritance while also improving generalization in terms of both utility and fairness. Third, disabling the annealing schedule (\textbf{w/o annealing}) also leads to a consistent drop in both utility and fairness. This is aligned with our intuition that teacher guidance should be stronger in the early stage to steer optimization toward a semantically meaningful region, and then gradually relaxed so that the student can better adapt to the downstream task without being overconstrained by the teacher.

\noindent\textbf{Pareto-Front and Trade-off Analysis.}
As shown in Fig.~\ref{fig:2}, we visualize the Pareto front in addition to the closest-to-utopia solution ($\lambda^\star$) reported in Tables~\ref{tab:hair_celeba_facet} and \ref{tab:fer_raf_affectnet}. Specifically, we test all models in the solution set $\mathcal S$, identify the Pareto-efficient solutions on the raw Pareto front \(\mathcal P\), and visualize them across the four cross-dataset directions. The baselines included in this trade-off analysis are \textbf{ERM+Fair} and three prior methods~\cite{jung2021fair,jiang2023chasing,wang2023robust}. We do not include two other methods~\cite{mandal2020ensuring,nam2020learning}, since they do not explicitly formulate a utility--fairness trade-off. The figure shows that our entire Pareto front clearly dominates the compared methods across all four dataset directions, providing a consistently better overall utility--fairness trade-off.


\section{Conclusion}
In this paper, we studied the problem of learning fair image classifiers whose predictive utility and fairness generalize across unseen real-world datasets under unknown distribution shift without using any additional data beyond the training set. To this end, we proposed a knowledge distillation framework that performs representation-level regularization on a compact student model through a fair semantic subspace constructed from a pretrained VLM teacher, without introducing any additional regularization terms to the loss function. To the best of our knowledge, this is the first work to show how a VLM can be leveraged to improve the generalizability of a student image classifier in terms of both utility and fairness. Moreover, our work extends prior fairness research, which has largely focused on binary settings and primarily tabular data, to fair image classification in multi-class and multi-group scenarios under real-world cross-dataset shift. Across four cross-dataset directions, our method consistently outperforms recent fairness baselines, not only for the selected closest-to-utopia solution but also over the overall Pareto front. We hope this work encourages further research on fairness generalization for real-world image classification under challenging deployment conditions.  Please refer to \textbf{Appendix \textcolor{red}{E}} for a discussion of the \textbf{Limitations} and \textbf{Broader Impact} of this work.

\clearpage
\section*{Acknowledgments}
Tangzheng Lian is fully funded by the Faculty of Natural, Mathematics \& Engineering Sciences (NMES) PhD studentship at King's College London.

\bibliography{Lian_references}

\appendix
\onecolumn

\section{Appendix \textcolor{red}{A.} Proof of Theorem 1}
\label{app:1}

\begin{proof}
We prove \textbf{Theorem 1} for each fairness metric step by step.

\paragraph{Step 1: upper bound for $\Delta_{\mathrm{EOD}}^{(w)}$.}
Recall the definition of total variation (TV) distance: for any probability distributions $P$ and $Q$, we have
\[
\mathrm{TV}(P,Q)=\frac{1}{2}\sum_{c=1}^{C}|P(c)-Q(c)|,
\]
we rewrite $\Delta_{\mathrm{EOD}}^{(w)}$ as
\begin{align}
\!\!\!\Delta_{\mathrm{EOD}}^{(w)}
&=
\sum_{y=1}^{C}
w_y\!\!\!\!\!\!
\sum_{1 \le g < g' \le G}
\!\!\!\!\!w_{g,g'|y}
\sum_{c=1}^{C}
\left|
\Pr(\hat{\mathbf{Y}}=c | \mathbf{Y}=y,\mathbf{G}=g)
-
\Pr(\hat{\mathbf{Y}}=c | \mathbf{Y}=y,\mathbf{G}=g')
\right|
\nonumber\\
&=
2
\sum_{y=1}^{C}
w_y\!\!\!\!\!
\sum_{1 \le g < g' \le G}
\!\!\!\!\!w_{g,g'|y}
\mathrm{TV}\left(
\Pr(\hat{\mathbf Y}=\cdot| \mathbf Y=y,\mathbf G=g),
\Pr(\hat{\mathbf Y}=\cdot| \mathbf Y=y,\mathbf G=g')
\right).
\label{eq:eodw_tv}
\end{align}

Next, for each fixed $y$, we apply the triangle inequality of TV distance around the class-conditional marginal distribution $\Pr(\hat{\mathbf Y}=\cdot\mid \mathbf Y=y)$:
\begin{align*}
\mathrm{TV}\!\left(
\Pr(\hat{\mathbf Y}=\cdot\mid \mathbf Y=y,\mathbf G=g),\,
\Pr(\hat{\mathbf Y}=\cdot\mid \mathbf Y=y,\mathbf G=g')
\right)
\nonumber\\
&\hspace{-5cm}\le
\mathrm{TV}\!\left(
\Pr(\hat{\mathbf Y}=\cdot\mid \mathbf Y=y,\mathbf G=g),\,
\Pr(\hat{\mathbf Y}=\cdot\mid \mathbf Y=y)
\right)
\\
&\hspace{-4cm}+
\mathrm{TV}\!\left(
\Pr(\hat{\mathbf Y}=\cdot\mid \mathbf Y=y),\,
\Pr(\hat{\mathbf Y}=\cdot\mid \mathbf Y=y,\mathbf G=g')
\right).
\end{align*}
Substituting this into Eq. \eqref{eq:eodw_tv} gives
\begin{align*}
\!\!\!\Delta_{\mathrm{EOD}}^{(w)}
&\le
2
\sum_{y=1}^{C}
w_y\!\!\!\!
\sum_{1 \le g < g' \le G}
\!\!\!\!w_{g,g'|y}
\Bigg[
\mathrm{TV}\left(
\Pr(\hat{\mathbf Y}=\cdot| \mathbf Y=y,\mathbf G=g),
\Pr(\hat{\mathbf Y}=\cdot| \mathbf Y=y)
\right)
\nonumber\\
&\hspace{4cm}+
\mathrm{TV}\left(
\Pr(\hat{\mathbf Y}=\cdot| \mathbf Y=y,\mathbf G=g'),
\Pr(\hat{\mathbf Y}=\cdot| \mathbf Y=y)
\right)
\Bigg].
\end{align*}

Substituting $w_{g,g'|y}=\Pr(\mathbf G=g\mid \mathbf Y=y)\Pr(\mathbf G=g'\mid \mathbf Y=y)$ into the previous line gives
\begin{align*}
\Delta_{\mathrm{EOD}}^{(w)}
&\le
2
\sum_{y=1}^{C}
w_y
\sum_{1 \le g < g' \le G}
\Pr(\mathbf G=g\mid \mathbf Y=y)\Pr(\mathbf G=g'\mid \mathbf Y=y)\\
&\hspace{4cm}\Bigg[
\mathrm{TV}\!\left(
\Pr(\hat{\mathbf Y}=\cdot\mid \mathbf Y=y,\mathbf G=g),\,
\Pr(\hat{\mathbf Y}=\cdot\mid \mathbf Y=y)
\right)
\nonumber\\
&\hspace{4cm}+
\mathrm{TV}\!\left(
\Pr(\hat{\mathbf Y}=\cdot\mid \mathbf Y=y,\mathbf G=g'),\,
\Pr(\hat{\mathbf Y}=\cdot\mid \mathbf Y=y)
\right)
\Bigg].
\end{align*}
We then split the sum into two parts:
\begin{align*}
\Delta_{\mathrm{EOD}}^{(w)}
&\le
2
\sum_{y=1}^{C}
w_y
\Bigg[
\sum_{1 \le g < g' \le G}
\Pr(\mathbf G=g\mid \mathbf Y=y)\Pr(\mathbf G=g'\mid \mathbf Y=y)\,\cdot\\[-0.3cm]&
\hspace{5cm}\mathrm{TV}\!\left(
\Pr(\hat{\mathbf Y}=\cdot\mid \mathbf Y=y,\mathbf G=g),\,
\Pr(\hat{\mathbf Y}=\cdot\mid \mathbf Y=y)
\right)
\nonumber\\
&\hspace{1.9cm}+
\sum_{1 \le g < g' \le G}
\Pr(\mathbf G=g\mid \mathbf Y=y)\Pr(\mathbf G=g'\mid \mathbf Y=y)\,\cdot
\\[-0.4cm]&
\hspace{4.5cm}\mathrm{TV}\!\left(
\Pr(\hat{\mathbf Y}=\cdot\mid \mathbf Y=y,\mathbf G=g'),\,
\Pr(\hat{\mathbf Y}=\cdot\mid \mathbf Y=y)
\right)
\Bigg].
\end{align*}

For the first part, for each group $g$, the total coefficient in front of
\[
\mathrm{TV}\!\left(
\Pr(\hat{\mathbf Y}=\cdot\mid \mathbf Y=y,\mathbf G=g),\,
\Pr(\hat{\mathbf Y}=\cdot\mid \mathbf Y=y)
\right)
\]
is
\[
\Pr(\mathbf G=g\mid \mathbf Y=y)\sum_{g'=g+1}^{G}\Pr(\mathbf G=g'\mid \mathbf Y=y),
\]
because in the first sum the same quantity appears whenever the pair is $(g,g')$ with $g'>g$.

For the second part, we first relabel the summation indices so that the argument of the TV distance is expressed using the same group index $g$. Specifically,
\begin{align*}
&\!\!\sum_{1 \le g < g' \le G}
\!\!\!\!\!\Pr(\mathbf G=g| \mathbf Y=y)\Pr(\mathbf G=g'| \mathbf Y=y)
\mathrm{TV}\!\left(
\Pr(\hat{\mathbf Y}=\cdot| \mathbf Y=y,\mathbf G=g'),
\Pr(\hat{\mathbf Y}=\cdot| \mathbf Y=y)
\right)
\nonumber\\
&\!\!=\!\!\!\!\!\!\!
\sum_{1 \le g' < g \le G}
\!\!\!\!\!\!\!\Pr(\mathbf G=g'| \mathbf Y=y)\Pr(\mathbf G=g| \mathbf Y=y)
\mathrm{TV}\!\left(
\Pr(\hat{\mathbf Y}=\cdot| \mathbf Y=y,\mathbf G=g),
\Pr(\hat{\mathbf Y}=\cdot| \mathbf Y=y)
\right).
\label{eq:relabel_second_part}
\end{align*}
This is only a relabeling of dummy indices, so the value of the sum does not change. Now, for each fixed $g$, the total coefficient in front of
\[
\mathrm{TV}\!\left(
\Pr(\hat{\mathbf Y}=\cdot\mid \mathbf Y=y,\mathbf G=g),\,
\Pr(\hat{\mathbf Y}=\cdot\mid \mathbf Y=y)
\right)
\]
in the second part is
\[
\Pr(\mathbf G=g\mid \mathbf Y=y)\sum_{g'=1}^{g-1}\Pr(\mathbf G=g'\mid \mathbf Y=y).
\]

We now sum over $g$ for the same quantity
\[
\mathrm{TV}\!\left(
\Pr(\hat{\mathbf Y}=\cdot\mid \mathbf Y=y,\mathbf G=g),\,
\Pr(\hat{\mathbf Y}=\cdot\mid \mathbf Y=y)
\right)
\]
and combining the first and second parts, we obtain
\begin{align}
\!\!\!\!\!\!\!\!\Delta_{\mathrm{EOD}}^{(w)}
&\le\!
2
\sum_{y=1}^{C}
\!w_y\!
\sum_{g=1}^{G}
\Pr(\mathbf G=g| \mathbf Y=y)\!
\Bigg[
\sum_{g'=g+1}^{G}\!\!\!\!\Pr(\mathbf G=g'| \mathbf Y=y)
\!+\!\!
\sum_{g'=1}^{g-1}\Pr(\mathbf G=g'| \mathbf Y=y)
\Bigg]
\nonumber\\
&\hspace{3.5cm}\cdot
\mathrm{TV}\!\left(
\Pr(\hat{\mathbf Y}=\cdot\mid \mathbf Y=y,\mathbf G=g),\,
\Pr(\hat{\mathbf Y}=\cdot\mid \mathbf Y=y)
\right).
\label{eq:app_eodw_triangle}
\end{align}

Moreover, for each fixed \(g\), the conditional probabilities over all groups sum to one:
\[
\sum_{k=1}^{G}\Pr(\mathbf G=k\mid \mathbf Y=y)=1.
\]
Splitting this sum into the terms with \(k<g\), the term \(k=g\), and the terms with \(k>g\), we obtain
\[
\sum_{k=1}^{g-1}\Pr(\mathbf G=k\mid \mathbf Y=y)
+
\Pr(\mathbf G=g\mid \mathbf Y=y)
+
\sum_{k=g+1}^{G}\Pr(\mathbf G=k\mid \mathbf Y=y)
=1.
\]
Therefore,
\[
\sum_{k=g+1}^{G}\Pr(\mathbf G=k\mid \mathbf Y=y)
+
\sum_{k=1}^{g-1}\Pr(\mathbf G=k\mid \mathbf Y=y)
=
1-\Pr(\mathbf G=g\mid \mathbf Y=y).
\]
Substituting this identity into the Eq. \eqref{eq:app_eodw_triangle} yields
\begin{align*}
\Delta_{\mathrm{EOD}}^{(w)}
&\le
2
\sum_{y=1}^{C}
w_y
\sum_{g=1}^{G}
\Pr(\mathbf G=g\mid \mathbf Y=y)
\Big(1-\Pr(\mathbf G=g\mid \mathbf Y=y)\Big)
\nonumber\\
&\hspace{3.5cm}\cdot
\mathrm{TV}\!\left(
\Pr(\hat{\mathbf Y}=\cdot\mid \mathbf Y=y,\mathbf G=g),\,
\Pr(\hat{\mathbf Y}=\cdot\mid \mathbf Y=y)
\right).
\end{align*}

Finally, since $1-\Pr(\mathbf G=g\mid \mathbf Y=y)\le 1$, it follows that
\begin{align}
\!\!\!\!\!\Delta_{\mathrm{EOD}}^{(w)}
&\le
2
\sum_{y=1}^{C}
w_y
\sum_{g=1}^{G}
\Pr(\mathbf G=g| \mathbf Y=y)\,
\mathrm{TV}\!\left(
\Pr(\hat{\mathbf Y}=\cdot| \mathbf Y=y,\mathbf G=g),
\Pr(\hat{\mathbf Y}=\cdot| \mathbf Y=y)
\right).
\label{eq:eodw_after_triangle}
\end{align}

We now apply Pinsker's inequality: for any two probability distributions $P$ and $Q$, we have
\[
\mathrm{TV}(P,Q)\le \sqrt{\frac{1}{2}D_{\mathrm{KL}}(P\|Q)},
\]
to each term in Eq. \eqref{eq:eodw_after_triangle}:
\begin{align*}
\Delta_{\mathrm{EOD}}^{(w)}
&\le\!
2
\sum_{y=1}^{C}
\!w_y\!
\sum_{g=1}^{G}
\!\Pr(\mathbf G=g| \mathbf Y=y)
\sqrt{
\frac{1}{2}
D_{\mathrm{KL}}
\!\left(\!
\Pr(\hat{\mathbf Y}=\cdot| \mathbf Y=y,\mathbf G=g)
\big\|\!
\Pr(\hat{\mathbf Y}=\cdot| \mathbf Y=y)
\right)
}.
\end{align*}

Next, since the square-root is concave, Jensen's inequality gives
\begin{align*}
\Delta_{\mathrm{EOD}}^{(w)}
&\le
\!2
\sum_{y=1}^{C}
\!w_y
\sqrt{
\frac{1}{2}\!
\sum_{g=1}^{G}
\!\Pr(\mathbf G=g| \mathbf Y=y)
D_{\mathrm{KL}}
\!\left(
\!\Pr(\hat{\mathbf Y}=\cdot| \mathbf Y=y,\mathbf G=g)
\big\|
\!\Pr(\hat{\mathbf Y}=\cdot|\mathbf Y=y)
\right)
}
\nonumber\\
&=
2
\sum_{y=1}^{C}
w_y
\sqrt{
\frac{1}{2}
I(\hat{\mathbf Y};\mathbf G\mid \mathbf Y=y)
}
\nonumber\\
&=
\sum_{y=1}^{C}
w_y
\sqrt{
2\,I(\hat{\mathbf Y};\mathbf G\mid \mathbf Y=y)
}.
\end{align*}

Applying Jensen's inequality again across $y$, and recalling that $w_y=\Pr(\mathbf Y=y)$, yields
\begin{align}
\Delta_{\mathrm{EOD}}^{(w)}
&\le
\sqrt{
2
\sum_{y=1}^{C}
\Pr(\mathbf Y=y)
I(\hat{\mathbf Y};\mathbf G\mid \mathbf Y=y)
}
\nonumber\\
&=
\sqrt{
2\,I(\hat{\mathbf Y};\mathbf G\mid \mathbf Y)
}.
\label{eq:eodw_haty_bound}
\end{align}

Finally, because $\hat{\mathbf Y}=f_C\!\left(f_P\!\left(f_E(\mathbf X)\right)\right)$ is obtained from $f_E(\mathbf X)$ through the mapping $f_C\circ f_P$, the conditional data processing inequality gives
\begin{equation}
I(\hat{\mathbf Y};\mathbf G\mid \mathbf Y)
\le
I\!\left(f_E(\mathbf X);\mathbf G\mid \mathbf Y\right).
\label{eq:conditional_dpi}
\end{equation}
Combining Eq. \eqref{eq:eodw_haty_bound} and Eq. \eqref{eq:conditional_dpi}, we obtain
\begin{equation*}
\Delta_{\mathrm{EOD}}^{(w)}
\le
\sqrt{2\,I\!\left(f_E(\mathbf X);\mathbf G\mid \mathbf Y\right)}.
\end{equation*}

\paragraph{Step 2: upper bound for $\Delta_{\mathrm{EOD}}$.}
Define
\[
A
=
\sum_{c=1}^{C}
\left|
\Pr(\hat{\mathbf{Y}}=c \mid \mathbf{Y}=y,\mathbf{G}=g)
-
\Pr(\hat{\mathbf{Y}}=c \mid \mathbf{Y}=y,\mathbf{G}=g')
\right|,
\]
which is nonnegative for every $(y,g,g')$. Then
\begin{equation*}
\Delta_{\mathrm{EOD}}^{(w)}
=
\sum_{y=1}^{C}
w_y
\sum_{1 \le g < g' \le G}
w_{g,g'|y}\,
A.
\end{equation*}
Since all terms are nonnegative, we can lower bound the weighted sum by replacing each weight with its minimum which is a constant that can be evaluated during training:
\begin{align*}
\Delta_{\mathrm{EOD}}^{(w)}
&\ge
(\min w_y)
(\min w_{g,g'|y})
\sum_{y=1}^{C}
\sum_{1 \le g < g' \le G}
A.
\end{align*}
Therefore,
\begin{align*}
\Delta_{\mathrm{EOD}}
&=
\frac{1}{C\binom{G}{2}}
\sum_{y=1}^{C}
\sum_{1 \le g < g' \le G}
A
\nonumber\\
&\le
\frac{\Delta_{\mathrm{EOD}}^{(w)}}{
C\binom{G}{2}
\left(\min w_y\right)
\left(\min w_{g,g'|y}\right)
}.
\end{align*}
Combining this with the bound proved in \textbf{Step 1} yields
\[
\Delta_{\mathrm{EOD}}
\le
\frac{\sqrt{2\,I\!\left(f_E(\mathbf X);\mathbf G\mid \mathbf Y\right)}}{
C\binom{G}{2}
\left(\min w_y\right)
\left(\min w_{g,g'|y}\right)
}.
\]

\paragraph{Step 3: upper bound for $\Delta_{\mathrm{EO}}^{(w)}$.} For every fixed $(y,g,g')$, the EO term is just one component of the EOD sum over $c$:
\begin{align*}
\left|
\Pr(\hat{\mathbf{Y}}=y | \mathbf{Y}=y,\mathbf{G}=g)
-
\Pr(\hat{\mathbf{Y}}=y | \mathbf{Y}=y,\mathbf{G}=g')
\right|
\nonumber\\
&\hspace{-4cm}\le
\sum_{c=1}^{C}
\left|
\Pr(\hat{\mathbf{Y}}=c | \mathbf{Y}=y,\mathbf{G}=g)
-
\Pr(\hat{\mathbf{Y}}=c | \mathbf{Y}=y,\mathbf{G}=g')
\right|.
\end{align*}
Multiplying both sides by the nonnegative weights $w_y w_{g,g'|y}$ and summing over all $y$ and $(g,g')$ gives
\[
\Delta_{\mathrm{EO}}^{(w)}
\le
\Delta_{\mathrm{EOD}}^{(w)}.
\]
Hence, by \textbf{Step 1},
\begin{equation}
\Delta_{\mathrm{EO}}^{(w)}
\le
\Delta_{\mathrm{EOD}}^{(w)}
\le
\sqrt{2\,I\!\left(f_E(\mathbf X);\mathbf G\mid \mathbf Y\right)}.
\label{eq:s1}
\end{equation}

\paragraph{Step 4: upper bound for $\Delta_{\mathrm{EO}}$.}
The same argument as in \textbf{Step 3} applies to the unweighted case. For every fixed $(y,g,g')$,
\begin{align*}
\left|
\Pr(\hat{\mathbf{Y}}=y | \mathbf{Y}=y,\mathbf{G}=g)
-
\Pr(\hat{\mathbf{Y}}=y |\ \mathbf{Y}=y,\mathbf{G}=g')
\right|
\nonumber\\
&\hspace{-4cm}\le
\sum_{c=1}^{C}
\left|
\Pr(\hat{\mathbf{Y}}=c | \mathbf{Y}=y,\mathbf{G}=g)
-
\Pr(\hat{\mathbf{Y}}=c | \mathbf{Y}=y,\mathbf{G}=g')
\right|.
\end{align*}
Averaging both sides uniformly over $y$ and $(g,g')$ yields
\[
\Delta_{\mathrm{EO}}
\le
\Delta_{\mathrm{EOD}}.
\]
Combining this with \textbf{Step 2} gives
\begin{equation}
\Delta_{\mathrm{EO}}
\le
\Delta_{\mathrm{EOD}}
\le
\frac{\sqrt{2\,I\!\left(f_E(\mathbf X);\mathbf G\mid \mathbf Y\right)}}{
C\binom{G}{2}
\left(\min w_y\right)
\left(\min w_{g,g'|y}\right)
}.
\label{eq:s2}
\end{equation}

We now conclude the proof of the theorem. For $
F=\{\Delta_{\mathrm{EOD}}^{(w)}
\mathcal,\, \Delta_{\mathrm{EO}}^{(w)}\},$
by Eq. \eqref{eq:s1}, one may take \(K_{ F}=1\). For $
F=\{\Delta_{\mathrm{EOD}}, \,\Delta_{\mathrm{EO}}\},$
by Eq. \eqref{eq:s2}, one may take
\[
K_{F}
=
\frac{1}{
C\binom{G}{2}
\left(\min w_y\right)
\left(\min w_{g,g'|y}\right)
}.
\]
Thus, in all cases, there exists a constant \(K_{F}>0\) such that
\[
F
\le
K_{F}\sqrt{2\,I\!\left(f_E(\mathbf X);\mathbf G\mid \mathbf Y\right)}.
\]
\end{proof}

\clearpage
\section{Appendix \textcolor{red}{B.} MI Estimator Sensitivity}

\begin{table*}[h]
\centering
\fontsize{9}{11}\selectfont
\setlength{\tabcolsep}{0.6pt}
\renewcommand{\arraystretch}{1}
\begin{adjustbox}{max width=\linewidth}
\begin{tabular}{l|ccccc|ccccc}
\toprule
\multirow{2}{*}{\textbf{Method}}
& \multicolumn{5}{c|}{\textbf{CelebA $\rightarrow$ FACET (Test)}}
& \multicolumn{5}{c}{\textbf{RAF-DB $\rightarrow$ AffectNet (Test)}} \\
\cmidrule(lr){2-6}\cmidrule(lr){7-11}
& \textbf{Acc} \textcolor{red}{$\uparrow$}
& $\Delta_{\mathrm{EO}} \downarrow$
& $\Delta_{\mathrm{EOD}} \downarrow$
& $\Delta_{\mathrm{EO}}^{(w)} \downarrow$
& $\Delta_{\mathrm{EOD}}^{(w)} \downarrow$
& \textbf{Acc} \textcolor{red}{$\uparrow$}
& $\Delta_{\mathrm{EO}} \downarrow$
& $\Delta_{\mathrm{EOD}} \downarrow$
& $\Delta_{\mathrm{EO}}^{(w)} \downarrow$
& $\Delta_{\mathrm{EOD}}^{(w)} \downarrow$ \\
\midrule
Ours (MINE) & $51.9_{\pm 0.9}$ & $13.8_{\pm 0.7}$ & $12.5_{\pm 0.6}$ & $6.2_{\pm 1.0}$ & $11.7_{\pm 1.3}$ & $58.3_{\pm 1.2}$ & $7.6_{\pm 0.6}$ & $6.6_{\pm 0.5}$ & $8.9_{\pm 0.6}$ & $6.2_{\pm 0.7}$ \\
Ours (HSIC) & $51.7_{\pm 0.8}$ & $\mathbf{9.9}_{\pm 0.6}$ & $31.5_{\pm 0.4}$ & $\mathbf{0.8}_{\pm 0.1}$ & $\mathbf{3.4}_{\pm 1.4}$ & $56.9_{\pm 1.4}$ & $7.8_{\pm 0.4}$ & $19.0_{\pm 0.5}$ & $\mathbf{1.0}_{\pm 0.1}$ & $\mathbf{2.4}_{\pm 1.3}$ \\
Ours (dCor) & $[52.8]_{\pm 0.7}$ & $[10.9]_{\pm 0.6}$ & $[9.0]_{\pm 0.5}$ & $[3.8]_{\pm 1.0}$ & $[9.2]_{\pm 1.2}$ & $[59.1]_{\pm 1.3}$ & $[5.8]_{\pm 0.5}$ & $[4.1]_{\pm 0.4}$ & $[4.9]_{\pm 1.2}$ & $[3.9]_{\pm 1.1}$ \\
\bottomrule
\end{tabular}
\end{adjustbox}
\caption{Sensitivity analysis of different MI estimators. A higher accuracy (\%) is better, while lower fairness violations (\%) are better. The best method is in bold, and the second-best is in brackets.}
\label{tab:estimator_sensitivity}
\end{table*}

Table~\ref{tab:estimator_sensitivity} reports the sensitivity of our framework to the choice of MI estimator. To study this, we conduct experiments on both classification tasks using one representative dataset direction for each task, and implement our method with different MI estimators. As shown in Table~\ref{tab:estimator_sensitivity}, dCor and HSIC achieve comparable performance, with similar utility and fairness across experiments, whereas MINE underperforms by a clear margin on fairness metrics. We attribute this to the fact that MINE \cite{pmlr-v80-belghazi18a} only approximates the lower bound of MI through the Donsker-Varadhan (DV) representation. Minimizing the lower bound, however, does not guarantee that MI is minimized. Moreover, MINE introduces an inherent approximation error in addition to stochastic error that could be reduced as the sample size increases, whereas dCor and HSIC are only subject to stochastic error. We therefore select HSIC as the default MI estimator in our implementation.

\section{Appendix \textcolor{red}{C.} Proof of Theorem 2}
\label{app:2}

\begin{proof}
The objective in Eq.~(5) in the main paper can be written as
\[
J(u)
=
(1-\alpha_e)d_{\mathbb S}(u,\bar z_i)^2
+
\alpha_e d_{\mathbb S}(u,v_i)^2.
\]

By the triangle inequality on \(\mathbb S^{d-1}\), we have
\begin{equation}
d_{\mathbb S}(u,\bar z_i)+d_{\mathbb S}(u,v_i)\ge d_{\mathbb S}(\bar z_i,v_i).
\label{eq:triangle_ineq_specialized_revised}
\end{equation}
Now expand \(J(u)\) by completing the square:
\begin{align}
J(u)
=(1-\alpha_e)d_{\mathbb S}(u,\bar z_i)^2
+
\alpha_e d_{\mathbb S}(u,v_i)^2
\nonumber&=
\Big(
d_{\mathbb S}(u,\bar z_i)
-
\alpha_e\big(d_{\mathbb S}(u,\bar z_i)+d_{\mathbb S}(u,v_i)\big)
\Big)^2
\nonumber\\
&\quad+
\alpha_e(1-\alpha_e)\big(d_{\mathbb S}(u,\bar z_i)+d_{\mathbb S}(u,v_i)\big)^2.
\label{eq:complete_square_revised}
\end{align}
Since the first term is nonnegative, Eq. \eqref{eq:complete_square_revised} implies
\[
J(u)
\ge
\alpha_e(1-\alpha_e)\big(d_{\mathbb S}(u,\bar z_i)+d_{\mathbb S}(u,v_i)\big)^2.
\]
Combining this with Eq. \eqref{eq:triangle_ineq_specialized_revised}, we obtain
\begin{equation}
J(u)\ge \alpha_e(1-\alpha_e)\theta_i^2.
\label{eq:lower_bound_revised}
\end{equation}

The equality in Eq. \eqref{eq:lower_bound_revised} holds if and only if both of the following conditions are satisfied:
\[
d_{\mathbb S}(u,\bar z_i)+d_{\mathbb S}(u,v_i)=d_{\mathbb S}(\bar z_i,v_i),
\qquad
d_{\mathbb S}(u,\bar z_i)=\alpha_e\big(d_{\mathbb S}(u,\bar z_i)+d_{\mathbb S}(u,v_i)\big).
\]
Using the first condition in the second gives
\[
d_{\mathbb S}(u,\bar z_i)=\alpha_ed_{\mathbb S}(\bar z_i,v_i),
\qquad
d_{\mathbb S}(u,v_i)=(1-\alpha_e)d_{\mathbb S}(\bar z_i,v_i).
\]
This means exactly that \(u\) lies on a minimizing geodesic from \(\bar z_i\) to \(v_i\). Since \(\bar z_i,v_i\in\mathbb S^{d-1}\) and \(d_{\mathbb S}(\bar z_i,v_i)=\arccos(\bar z_i^\top v_i)\in[0,\pi)\), the minimizing geodesic between them is the great-circle arc contained in the two-dimensional plane spanned by \(\bar z_i\) and \(v_i\). To parametrize this arc explicitly, we construct an orthonormal basis for that plane. We already have one unit vector, namely \(\bar z_i\). The second unit vector is obtained by taking the component of \(v_i\) orthogonal to \(\bar z_i\) and normalizing it:
\[
w_i
=
\frac{v_i-(\bar z_i^\top v_i)\bar z_i}
{\|v_i-(\bar z_i^\top v_i)\bar z_i\|_2}
=
\frac{v_i-\cos (d_{\mathbb S}(\bar z_i,v_i)\,)\bar z_i}{\sin d_{\mathbb S}(\bar z_i,v_i)}.
\]
By construction, \(w_i\) is orthogonal to \(\bar z_i\), has unit norm, and lies in the plane spanned by \(\bar z_i\) and \(v_i\). Hence \(\{\bar z_i,w_i\}\) is an orthonormal basis of that plane. In this basis, \(v_i\) has the decomposition
\[
v_i=\cos (d_{\mathbb S}(\bar z_i,v_i))\,\bar z_i+\sin (d_{\mathbb S}(\bar z_i,v_i))\,w_i.
\]

We now parametrize the great-circle arc from \(\bar z_i\) to \(v_i\). In the orthonormal basis \(\{\bar z_i,w_i\}\), this arc is exactly the unit-circle arc
\[
\tilde\gamma(t)=\cos t\,\bar z_i+\sin t\,w_i,
\qquad t\in[0,d_{\mathbb S}(\bar z_i,v_i)].
\]
This curve lies on \(\mathbb S^{d-1}\), since
\[
\|\tilde\gamma(t)\|_2^2=\cos^2 t+\sin^2 t=1,
\]
and it joins the two endpoints because
\[
\tilde\gamma(0)=\bar z_i,
\qquad
\tilde\gamma(\theta_i)=\cos\theta_i\,\bar z_i+\sin\theta_i\,w_i=v_i.
\]
Thus, \(\tilde\gamma(t)\) is precisely the minimizing geodesic from \(\bar z_i\) to \(v_i\), parameterized by arc length. Therefore, the minimizer found above is \(\tilde\gamma(\alpha_e d_{\mathbb S}(\bar z_i,v_i))\).

Substituting the expression of \(w_i\) into \(\tilde\gamma(t)\) gives
\[
\tilde\gamma(t)
=
\cos t\,\bar z_i
+
\sin t\,\frac{v_i-\cos (d_{\mathbb S}(\bar z_i,v_i)\,)\bar z_i}{\sin d_{\mathbb S}(\bar z_i,v_i)}
=
\left(
\cos t-\frac{\cos d_{\mathbb S}(\bar z_i,v_i)\sin t}{\sin d_{\mathbb S}(\bar z_i,v_i)}
\right)\bar z_i
+
\frac{\sin t}{\sin d_{\mathbb S}(\bar z_i,v_i)}v_i.
\]
Using the identity
\[
\sin(d_{\mathbb S}(\bar z_i,v_i)-t)=\sin d_{\mathbb S}(\bar z_i,v_i)\cos t-\cos d_{\mathbb S}(\bar z_i,v_i)\sin t,
\]
we obtain
\[
\tilde\gamma(t)
=
\frac{\sin(d_{\mathbb S}(\bar z_i,v_i)-t)}{\sin d_{\mathbb S}(\bar z_i,v_i)}\,\bar z_i
+
\frac{\sin t}{\sin d_{\mathbb S}(\bar z_i,v_i)}\,v_i.
\]
Finally, setting \(t=\alpha_ed_{\mathbb S}(\bar z_i,v_i)\) yields
\[
\hat u_i^{(e)}
=
\frac{\sin((1-\alpha_e)d_{\mathbb S}(\bar z_i,v_i))}{\sin d_{\mathbb S}(\bar z_i,v_i)}\,\bar z_i
+
\frac{\sin(\alpha_e d_{\mathbb S}(\bar z_i,v_i))}{\sin d_{\mathbb S}(\bar z_i,v_i)}\,v_i.
\]
\end{proof}

\section{Appendix \textcolor{red}{D.} Datasets}
\label{app:3}

\noindent\textbf{CelebA} is a widely used benchmark for fairness in facial attribute classification. Although it was originally designed as a multi-label classification dataset with 40 binary facial attributes, we reformulate it as a multi-class classification task by selecting images whose classes are mutually exclusive, such that each face image belongs to only one hairstyle category. We follow the original train/validation/test split. After preprocessing, the dataset contains 36,617 training images, 3,835 validation images, and 4,899 test images, for a total of 45,351 images.

\noindent\textbf{FACET} is a publicly available benchmark created by Meta AI for evaluating fairness in computer vision. It contains approximately 32,000 images annotated with various attributes, including perceived gender, age, and skin tone. Since the original dataset provides bounding boxes for each person, we crop each individual from the original images to obtain 49,550 single-person images. For the classification task, similar to CelebA, we formulate it as a multi-class classification problem by selecting images with mutually exclusive hairstyle classes. To align the perceived gender and age annotations with CelebA, we merge the original FACET age categories \emph{young}, \emph{middle}, and \emph{old} into a binary attribute by combining \emph{young} and \emph{middle} into a single \emph{young} group. We also exclude samples labeled as non-binary or unsure for perceived gender and age. As there is no standard splitting protocol for FACET, we randomly split the dataset into train, validation, and test sets with a ratio of 6:2:2. After preprocessing, the dataset contains 7,007 training images, 2,335 validation images, and 2,337 test images, for a total of 11,679 images.

\noindent\textbf{RAF-DB} is an in-the-wild facial expression dataset annotated by 40 expert annotators over seven basic categories: neutral, happiness, surprise, sadness, anger, disgust, and fear. We focus only on the expression categories used in the main paper, since the remaining categories become too sparse after further splitting them into race subgroups to support statistically meaningful evaluation. As the original dataset provides only facial expression annotations, we incorporate perceived race annotations and adopt the train/validation/test split protocol from prior work~\cite{hu2025rethinking}. The race group \emph{Indian} is excluded because there are too few samples labeled as Indian in the test split. After preprocessing, the dataset contains 7,208 training images, 1,922 validation images, and 4,110 test images, for a total of 13,240 images.

\noindent\textbf{AffectNet} is the largest in-the-wild facial expression dataset, containing 286,339 face images. We use the version annotated with seven expression categories and classify the same set of expressions as described in the main paper to remain consistent with RAF-DB. While the original dataset provides only facial expression annotations, we incorporate perceived race annotations and adopt the train/validation/test split protocol from prior work~\cite{hu2025rethinking}. The race group \emph{Indian} is excluded to maintain consistency with RAF-DB. After preprocessing, the dataset contains 129,242 training images, 35,178 validation images, and 70,765 test images, for a total of 235,185 images.

\noindent\textbf{Quantifying Distribution Shifts.}
To characterize how the datasets described above differ in our four transfer settings, we compare shifts in class proportions and image features against an in-distribution (ID) baseline. The ID comparison uses the source training and validation splits, while the out-of-distribution (OOD) comparison uses the source training split and the target test split.

We quantify differences in class proportions using the base-2 Jensen--Shannon divergence (JSD) between the empirical label distributions. To assess covariate shift in feature space, we compute the normalized squared maximum mean discrepancy ($\mathrm{nMMD}^2$) with an RBF kernel on $\ell_2$-normalized CLIP ViT-L/14 image features. For each task, we pool training features from 1,000 randomly sampled images per dataset and set the squared kernel bandwidth to the median pairwise squared distance in this pool. We use the same bandwidth for both transfer directions; no test images are used to select it. The reported $\mathrm{nMMD}^2$ values are averaged over five draws of 1,000 images per split.

\begin{center}
\begin{minipage}{0.85\linewidth}
\centering
\begin{tabular}{lcccc}
\toprule
& \multicolumn{2}{c}{\textbf{JSD}} & \multicolumn{2}{c}{$\boldsymbol{\mathrm{nMMD}^2}$} \\
\cmidrule(lr){2-3}\cmidrule(lr){4-5}
\textbf{Transfer direction} & \textbf{ID} & \textbf{OOD} & \textbf{ID} & \textbf{OOD} \\
\midrule
CelebA $\rightarrow$ FACET & $5.6 \times 10^{-3}$ & $1.1 \times 10^{-1}$ & $6.9 \times 10^{-4}$ & $6.8 \times 10^{-2}$ \\
FACET $\rightarrow$ CelebA & $1.8 \times 10^{-4}$ & $1.0 \times 10^{-1}$ & $3.7 \times 10^{-4}$ & $6.6 \times 10^{-2}$ \\
RAF-DB $\rightarrow$ AffectNet & $1.4 \times 10^{-5}$ & $2.1 \times 10^{-2}$ & $4.2 \times 10^{-4}$ & $2.4 \times 10^{-2}$ \\
AffectNet $\rightarrow$ RAF-DB & $4.8 \times 10^{-7}$ & $2.4 \times 10^{-2}$ & $4.1 \times 10^{-4}$ & $2.2 \times 10^{-2}$ \\
\bottomrule
\end{tabular}
\captionof{table}{Distribution discrepancies across the four transfer directions. ID compares source training and source validation splits. OOD compares source training and target test splits.}
\label{tab:distribution_shifts}
\end{minipage}
\end{center}

As shown in Table~\ref{tab:distribution_shifts}, the OOD discrepancy exceeds the corresponding ID baseline in all four directions for both metrics. The smallest OOD-to-ID ratio is approximately $20\times$ for JSD and $54\times$ for $\mathrm{nMMD}^2$, indicating that cross-dataset evaluation introduces larger differences in both class proportions and image features than the within-source comparison.

\FloatBarrier
\section{Appendix \textcolor{red}{E.} Limitations and Broader Impact}
\label{app:4}

\textbf{Discussions and Limitations.} Despite our best effort to identify diverse real-world, in-the-wild, human-centric image datasets that share the same multi-group sensitive labels and multi-class task labels, so as to fit our cross-dataset evaluation setting, our empirical study is still limited to two image classification tasks with four cross-dataset transfer directions. As such, it may not cover the full diversity of image classification problems. However, we note that our evaluation setting is already stronger and closer to real-world deployment than most prior fairness benchmarks, which have primarily focused on tabular data, binary classification, binary sensitive attributes, and artificial, synthetic, or otherwise weaker predefined distribution shifts. The extent to which the proposed framework generalizes to other visual domains remains to be explored.

We also acknowledge that the sensitive groups considered in our experiments are imperfect and do not fully capture the full diversity of sensitive attributes. However, this is a limitation of the currently available datasets rather than of the proposed method itself, since our framework can handle sensitive attributes with an arbitrary number of groups as long as they are annotated. Moreover, the current evaluation focuses on the most widely adopted group and intersectional fairness notions. Exploring other fairness notions is left for future work.

Additionally, our hyperparameter-selection procedure chooses the trade-off parameter $\lambda$ using only source-domain validation data. As in the standard evaluation setting of other research on generalization, such as domain generalization, this reflects a realistic scenario in which the target distribution is unknown. Nevertheless, this procedure may still favor trade-offs that are better aligned with the source distribution than with unseen target distributions. Developing more robust model-selection strategies for fairness under distribution shift is left for future work.

\textbf{Broader Impact.} Our work contributes to the development of image classifiers that are more robust to unknown real-world distribution shifts. As noted in Footnote~1 of the main paper, we focus on pure computer vision analysis in which the sensitive attributes are visually perceived. As a result, the fairness achieved by these classifiers should be interpreted as similar performance across groups defined by differences in visual appearance, rather than across true demographic attributes. Any use of this line of work must therefore be accompanied by clear transparency about the use of perceived attributes. Claiming that such classifiers are fair across true demographic groups would constitute a misuse and misinterpretation of our work.




\end{document}